\ifdefined\pdfoutput\pdfoutput=1\fi
\documentclass[11pt,a4paper]{article}

\PassOptionsToPackage{hyperfootnotes=false}{hyperref}
\PassOptionsToPackage{table}{xcolor}
\usepackage[normalem]{ulem}
\usepackage{amsmath,amsthm,mathtools}
\usepackage{style}
\usepackage[numbers,sort&compress]{natbib}
\usepackage{graphicx,booktabs,tabularx,array,enumitem,multirow}
\usepackage[font=small,labelfont=bf]{caption}
\usepackage{subcaption}

\newtheorem{proposition}{Proposition}
\graphicspath{{figures/}}
\newcommand{\papertitle}{Phycoder: Physical Coding Model via Efficient Reinforcement Learning for Generalizable and Native Robot-Use}
\newcommand{\paperdate}{December 9, 2026}
\newcommand{\authorref}[1]{\texorpdfstring{\textsuperscript{#1}}{}}
\newcommand{\paperauthors}{%
  Xvyuan~Liu\authorref{1,*}, Honglin~Zhang\authorref{1,*},
  Zhiheng~Zheng\authorref{1,\(\ddagger\)}, Zhaolu~Wang\authorref{3,\(\ddagger\)},
  Zhuohang~Li\authorref{1}, Jingbo~Xu\authorref{1}, Yuwei~Du\authorref{1},
  Jianjie~Fang\authorref{1}, Xin~Zhang\authorref{2}, Rongze~Tang\authorref{3},
  Wentao~Jiang\authorref{4}, Zinuo~Zhang\authorref{1}, Changxi~Wen\authorref{1},
  Xinchang~Zhang\authorref{1}, Zekai~Chen\authorref{1},
  Lihong~Wang\authorref{3}, Liangwei~Qin\authorref{2},
  Yiping~Ma\authorref{2}, Shuohang~Zhang\authorref{2}, Haisheng~Su\authorref{2},
  Fengli~Xu\authorref{1}, Chen~Gao\authorref{1,\textdagger},
  Wei~Wu\authorref{2}, Yong~Li\authorref{1,\textdagger}}

\hypersetup{
  pdfauthor={\paperauthors},
  pdftitle={Phycoder: Physical Coding Model via Efficient Reinforcement Learning for Generalizable and Native Robot-Use},
  pdfsubject={Phycoder physical coding model for native robot-use agents via SPARK reinforcement learning},
  pdfkeywords={Phycoder, physical coding model, SPARK, robot-use reinforcement learning, multimodal reasoning models, Markovian memory, action chunking}
}
\definecolor{SparkMint}{HTML}{EEF7F5}
\definecolor{SparkStone}{HTML}{F7F7F4}
\definecolor{SparkSagePill}{HTML}{E6F4F1}
\definecolor{SparkTealDark}{HTML}{0F766E}
\definecolor{SparkSlate}{HTML}{334E68}
\definecolor{SparkMuted}{HTML}{64748B}
\definecolor{SparkCoralBg}{HTML}{FEF2F2}
\definecolor{SparkCoralText}{HTML}{C25934}
\newcommand{\yespill}{{\color{SparkTealDark}\bfseries\(\checkmark\)}}
\newcommand{\nopill}[1][]{{\color{SparkCoralText}\bfseries\(\times\)#1}}

\DeclareRobustCommand{\metric}[1]{\ifcsname evidence@#1\endcsname\csname evidence@#1\endcsname\else\PackageError{spark-evidence}{Missing verified metric #1}{Use an evidence key or the pending macro.}\fi}
\DeclareRobustCommand{\pending}[1]{\ifcsname evidence@#1\endcsname\csname evidence@#1\endcsname\else\textit{Pending}\fi}
\expandafter\def\csname evidence@BACKBONE_MODEL\endcsname{Qwen3.8-27B}
\expandafter\def\csname evidence@BIRTH_ORDER_LONG_ADMISSION_GAIN\endcsname{57.6\%}
\expandafter\def\csname evidence@BIRTH_ORDER_SUITE_SKEW\endcsname{\ensuremath{<}2\%}
\expandafter\def\csname evidence@COMPUTE_GAIN_LIBERO\endcsname{\ensuremath{>}10x}
\expandafter\def\csname evidence@ENTROPY_SAFE_REF\endcsname{0.386}
\expandafter\def\csname evidence@FASTRUA_DIRECT_ROBOLAB\endcsname{45.0\%}
\expandafter\def\csname evidence@FASTRUA_DIRECT_SECONDS\endcsname{14.0}
\expandafter\def\csname evidence@FASTRUA_DIRECT_TOKENS\endcsname{4,574}
\expandafter\def\csname evidence@FASTRUA_ERQA_GAIN\endcsname{-4.25 pp}
\expandafter\def\csname evidence@FASTRUA_TEACHER_TRAJECTORIES\endcsname{2,793}
\expandafter\def\csname evidence@FRONTIER_NOISE_RATIO\endcsname{4.86x}
\expandafter\def\csname evidence@LONG_FIRST_TURN_GRASP\endcsname{79.6\%}
\expandafter\def\csname evidence@MARKORL_BASE_FIXED200_1D\endcsname{8.1\%}
\expandafter\def\csname evidence@MARKORL_BEST_FIXED200_1D\endcsname{75.0\%}
\expandafter\def\csname evidence@MARKORL_BEST_GOAL\endcsname{70.0\%}
\expandafter\def\csname evidence@MARKORL_BEST_LONG\endcsname{47.5\%}
\expandafter\def\csname evidence@MARKORL_BEST_OBJECT\endcsname{95.0\%}
\expandafter\def\csname evidence@MARKORL_BEST_ROUNDS\endcsname{2.89}
\expandafter\def\csname evidence@MARKORL_BEST_SPATIAL\endcsname{87.5\%}
\expandafter\def\csname evidence@MARKORL_COMPUTE_H100\endcsname{3.1k}
\expandafter\def\csname evidence@MARKORL_ENTROPY_MIN\endcsname{0.399}
\expandafter\def\csname evidence@MARKORL_GOAL_LEAD_99\endcsname{+8.6 pp}
\expandafter\def\csname evidence@MARKORL_OVERFLOW\endcsname{0.0\%}
\expandafter\def\csname evidence@MARKORL_PEAK_PROMPT_K\endcsname{9.4k}
\expandafter\def\csname evidence@MARKORL_PREM_MEM_PCT\endcsname{0.0\%}
\expandafter\def\csname evidence@MARKORL_ROUNDS_COMPRESSION\endcsname{6.8x}
\expandafter\def\csname evidence@MARKORL_SPATIAL_LEAD_99\endcsname{+1.7 pp}
\expandafter\def\csname evidence@MARKORL_THINK_1R_MED\endcsname{801}
\expandafter\def\csname evidence@MARKORL_THINK_4P_K\endcsname{11.6k}
\expandafter\def\csname evidence@MARKORL_THINK_EP_SPAN\endcsname{14.5x}
\expandafter\def\csname evidence@MARKORL_THINK_REC_RATIO_1D\endcsname{2.4x}
\expandafter\def\csname evidence@MARKORL_THINK_REC_TURN_K\endcsname{1.89k}
\expandafter\def\csname evidence@PARETO_GATE_TRAIN_SPEEDUP\endcsname{2.17x}
\expandafter\def\csname evidence@PEAR_AST_MAX\endcsname{80.6\%}
\expandafter\def\csname evidence@PEAR_CONTEXT_SIZE\endcsname{256k}
\expandafter\def\csname evidence@PEAR_LIBERO\endcsname{74.4\%}
\expandafter\def\csname evidence@PEAR_LIBERO_GOAL\endcsname{61.4\%}
\expandafter\def\csname evidence@PEAR_LIBERO_H100_CLEAN\endcsname{33k}
\expandafter\def\csname evidence@PEAR_LIBERO_LONG_OVERFLOW\endcsname{33\%}
\expandafter\def\csname evidence@PEAR_LIBERO_SPATIAL\endcsname{85.8\%}
\expandafter\def\csname evidence@PEAR_PLUS_INITIAL_STATE\endcsname{37.9\%}
\expandafter\def\csname evidence@PEAR_PRO\endcsname{62.1\%}
\expandafter\def\csname evidence@PEAR_ROBODOJO_OVERFLOW\endcsname{68.5\%}
\expandafter\def\csname evidence@PEAR_ROUNDS_MEAN\endcsname{19.7}
\expandafter\def\csname evidence@PEAR_TOKENS_MEAN\endcsname{94k}
\expandafter\def\csname evidence@R3_SPATIAL_DELTA\endcsname{-25.0 pp}
\expandafter\def\csname evidence@STEP0_ENTROPY_H0\endcsname{0.463}
\expandafter\def\csname evidence@TAD_ACTION_SHARE_TARGET\endcsname{50.0\%}
\expandafter\def\csname evidence@TAD_THINK_SHARE\endcsname{86.6\%}
\expandafter\def\csname evidence@TAD_THINK_SHARE_RANGE\endcsname{86.3--86.7\%}
\expandafter\def\csname evidence@WARM_LIBERO_PLUS_INIT\endcsname{80.0\%}
\expandafter\def\csname evidence@WARM_LIBERO_PRO\endcsname{72.34\%}
\expandafter\def\csname evidence@WARM_SINGLE_ARM_BASE\endcsname{79.17\%}
\expandafter\def\csname evidence@WARM_SINGLE_ARM_FINAL\endcsname{93.33\%}
\expandafter\def\csname evidence@WARM_STD2000\endcsname{81.35\%}
\expandafter\def\csname evidence@WARM_STD2000_GOAL\endcsname{79.2\%}
\expandafter\def\csname evidence@WARM_STD2000_LONG\endcsname{62.0\%}
\expandafter\def\csname evidence@WARM_STD2000_OBJECT\endcsname{96.4\%}
\expandafter\def\csname evidence@WARM_STD2000_SPATIAL\endcsname{87.8\%}
\expandafter\def\csname evidence@WARM_TABLE6_BASE\endcsname{80.84\%}
\expandafter\def\csname evidence@WARM_TABLE6_FINAL\endcsname{81.12\%}
\expandafter\def\csname evidence@WARM_TABLE6_GAIN\endcsname{+0.28 pp}
\expandafter\def\csname evidence@WARM_THINK_ELASTICITY\endcsname{52.1x}
\expandafter\def\csname evidence@WARM_TWOARMLIFT_BASE\endcsname{15.0\%}
\expandafter\def\csname evidence@WARM_TWOARMLIFT_FINAL\endcsname{90.0\%}

\newcommand{\OODProSpark}{62.4\%}

\newcommand{\OODPlusPear}{62.2\%}
\newcommand{\OODPlusSpark}{72.5\%}

\newcommand{\OODInitSpark}{80.0\%}

\newcommand{\OODStatusParagraph}{Evaluated zero-shot under the identical pure-URDF interface as shown in Figure~\ref{fig:ood}, the from-zero \textbf{Phycoder} policy trained via \textbf{SPARK} delivers decisive gains across physical and environmental perturbations while also outperforming PEAR on compositional generalization. On \textbf{LIBERO-Plus}, Phycoder achieves \textbf{\OODPlusSpark{}} overall versus \OODPlusPear{} for PEAR, a margin of \textbf{10.3 percentage points} while completing wins in just \(2.32\) mean rounds. This advantage is largest on dynamic physical shifts where full-history policies collapse: under \emph{Robot Initial-State} perturbations, where PEAR drops to \metric{PEAR_PLUS_INITIAL_STATE}, Phycoder doubles robustness to \textbf{\OODInitSpark{}}, leading by \textbf{42.1 percentage points}. Phycoder likewise reaches \textbf{80.0\%} versus 60.0\% under \emph{Sensor Noise} for a \textbf{20.0-percentage-point} gain, \textbf{77.5\%} versus 70.8\% on \emph{Background Textures}, and \textbf{70.0\%} versus 65.4\% on \emph{Objects Layout}. On \textbf{LIBERO-Pro}, Phycoder reaches \textbf{\OODProSpark{}} macro success versus \metric{PEAR_PRO} for PEAR in \(3.08\) mean rounds per win, achieving \textbf{74.1\%} under language paraphrasing with \textbf{100.0\%} on Object and \textbf{90.0\%} on Spatial tasks, alongside \textbf{59.7\%} on object restyling and \textbf{59.4\%} on task composition with \textbf{95.0\%} on Spatial tasks. Appendix~\ref{app:warm_start} further demonstrates that continued online SPARK scaling from a warm-started checkpoint lifts Phycoder to \metric{WARM_LIBERO_PRO} on LIBERO-Pro while preserving \metric{WARM_LIBERO_PLUS_INIT} success under initial-state shifts.}

\begin{document}

\Cover{
  title={\papertitle},
  authors={\paperauthors},
  affils={%
    \textsuperscript{1}Tsinghua University\quad
    \textsuperscript{2}Manifold AI\quad
    \textsuperscript{3}Zhongguancun Academy\quad
    \textsuperscript{4}Xi'an Jiaotong University\\
    \textbf{\textsuperscript{*,\(\ddagger\)}Equal contribution; order decided by a coin flip.\quad
    \textsuperscript{\textdagger}Corresponding authors.}},
  abstract={\textbf{Abstract.} Turning generalist vision-language models into native robot-use agents via online reinforcement learning promises to unify reasoning and physical control without demonstrations or bespoke action heads. Yet existing end-to-end RL pipelines concatenate every past frame and thought into one growing transcript, spending 33k H100 GPU-hours on LIBERO while hitting 256k context limits, whereas distillation pipelines rely on closed-source teachers and external 3D tools that sacrifice native reasoning. We trace this bottleneck to two root causes: conflating per-turn deliberation depth with cross-turn transcript length, and applying single-state text RL across branching physical trajectories. We present \textbf{Phycoder}, a physical coding model trained directly from binary simulation rewards via \textbf{SPARK}, our efficient robot-use RL framework. Inside a constant Markov state of live RGB views and verified physical receipts, Phycoder compiles scene understanding into executable 6-DoF motion chunks while preserving native \texttt{<think>}, optimized by SPARK through state-aligned credit assignment, balanced thought--action gradients, and frontier self-replay with zero demonstrations, zero 3D tools, and zero manual curricula. Trained from the Qwen3.8-27B base model across all 40 LIBERO tasks from Step~0, Phycoder surpasses PEAR at 75.0\% versus 74.4\% in 3.1k H100 GPU-hours, using over 10\(\times\) less compute, 6.8\(\times\) fewer interaction rounds, and zero context overflow. It further reaches 72.5\% zero-shot on LIBERO-Plus, leading PEAR by 10.3 percentage points overall and doubling initial-state robustness to 80.0\%.
},
  date={\paperdate},
  pageurl={https://manifoldai-research.github.io/phycoder/},
  modelurl={https://huggingface.co/manifoldai-research/phycoder},
  corr={Chen Gao, \href{mailto:chgao96@gmail.com}{\texttt{chgao96@gmail.com}};
        Yong Li, \href{mailto:liyong07@tsinghua.edu.cn}{\texttt{liyong07@tsinghua.edu.cn}}},
  headerlogo={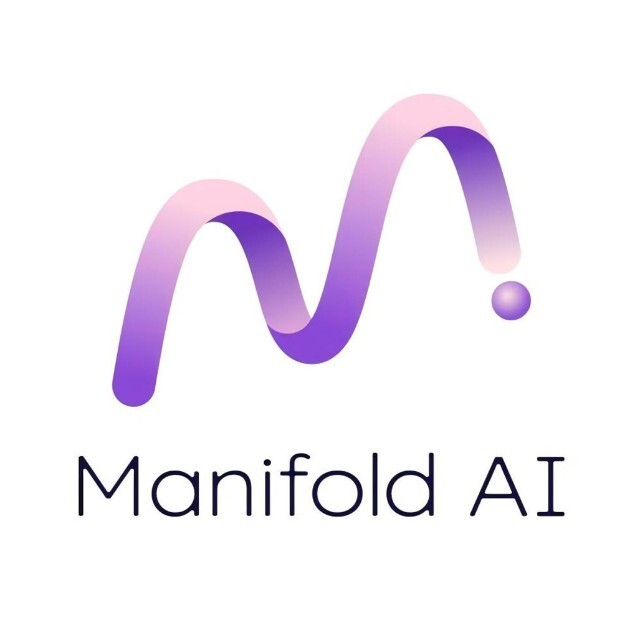},
  headerdate={\paperdate}
}

\begin{figure}[t]
  \centering
  \includegraphics[width=\textwidth]{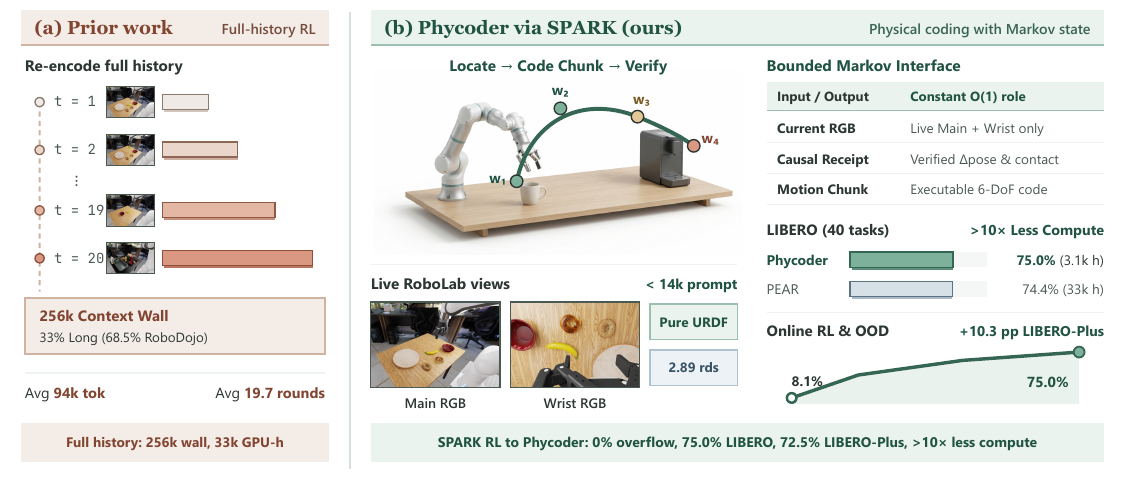}
  \vskip -0.05in
  \caption{\textbf{Training Phycoder, a physical coding model for native robot-use, via SPARK reinforcement learning.} \emph{Panel a:} Full-history robot RL re-encodes every past frame and reasoning trace, hitting a \metric{PEAR_CONTEXT_SIZE} context wall across \metric{PEAR_ROUNDS_MEAN} rounds per episode and \metric{PEAR_LIBERO_H100_CLEAN} H100 GPU-hours. \emph{Panel b:} Trained from Base via \textbf{SPARK} with zero demonstrations, zero curriculum, and pure-URDF control, \textbf{Phycoder} compiles live visual states and physical receipts into executable 6-DoF waypoint chunks inside a bounded prompt below \(14\text{k}\) tokens with \metric{MARKORL_OVERFLOW} overflow. It reaches \metric{MARKORL_BEST_FIXED200_1D} in \metric{MARKORL_COMPUTE_H100} H100 GPU-hours, using \metric{COMPUTE_GAIN_LIBERO} less compute and \metric{MARKORL_ROUNDS_COMPRESSION} fewer rounds than PEAR while achieving \OODPlusSpark{} zero-shot on LIBERO-Plus and \metric{MARKORL_THINK_EP_SPAN} adaptive \texttt{<think>} scaling.}
  \label{fig:teaser}
\end{figure}

\section{Introduction}
\label{sec:intro}

Turning general vision-language reasoning models~\citep{guo2025r1,yang2025qwen3,zhao2025embodiedr} into native \emph{robot-use} agents through efficient reinforcement learning, without human demonstrations, external 3D perception tools, or bespoke action heads~\citep{brohan2023rt2,kim2024openvla,black2025pi0}, remains a central challenge in embodied AI~\citep{pear2026,fastrua2026}. In this native robot-use paradigm, a general VLM observes raw RGB frames and emits physical robot control directly in its language interface, acting as a \emph{physical coding model} that translates visual scene understanding into executable robotic motion programs verified by physical execution feedback~\citep{zhang2026r2si}.

Current robot-use post-training pipelines remain trapped between extreme RL inefficiency and teacher dependence. On the end-to-end RL side, PEAR~\citep{pear2026} trains the \metric{BACKBONE_MODEL} base model, hereafter referred to as Base, from binary simulator rewards by concatenating every past visual frame, reasoning block, and single-step command into one expanding transcript. Averaging \metric{PEAR_ROUNDS_MEAN} rounds and \metric{PEAR_TOKENS_MEAN} tokens per robot episode pushes context toward \metric{PEAR_CONTEXT_SIZE}, consuming \metric{PEAR_LIBERO_H100_CLEAN} H100 GPU-hours on LIBERO. Even after manually withholding LIBERO-Long during Stage~1, PEAR still overflows its \metric{PEAR_CONTEXT_SIZE} window on \metric{PEAR_LIBERO_LONG_OVERFLOW} of LIBERO-Long and \metric{PEAR_ROBODOJO_OVERFLOW} of RoboDojo episodes while dropping to \metric{PEAR_PLUS_INITIAL_STATE} under LIBERO-Plus initial-state shifts~\citep{fei2026liberoplus}. Conversely, Fast-RUA~\citep{fastrua2026} bypasses robot RL exploration by distilling \metric{FASTRUA_TEACHER_TRAJECTORIES} closed-source teacher trajectories, attaching external 3D RGB-D tools, and disabling \texttt{<think>}. That shortcut degrades embodied reasoning by 4.25 percentage points on ERQA~\citep{gemini2025erqa} and breaks down under direct RL, where removing teacher SFT inflates responses to \metric{FASTRUA_DIRECT_TOKENS} tokens and \metric{FASTRUA_DIRECT_SECONDS}s per step while reducing RoboLab generalization to \metric{FASTRUA_DIRECT_ROBOLAB}.

We show that this trade-off between compute explosion and cognitive loss stems from two structural insights about physical reinforcement learning. \textbf{First, per-turn deliberation depth must be decoupled from cross-turn transcript length.} Prior work conflates thinking deeply about the current physical scene with retaining every stale visual frame from prior turns. Because the physical workspace itself preserves the Markov state in live RGB views and robot proprioception, replacing growing transcripts with an \(\mathcal{O}(1)\) prompt of current observations and simulator-verified execution receipts cuts compute by over \(10\times\) while \emph{freeing} the policy to expand native \texttt{<think>} compute by \(14.5\times\) to \(52.1\times\) whenever contact slips or occlusions arise. \textbf{Second, group RL must resolve branching-state credit asymmetry.} Text-domain GRPO implicitly assumes every rollout in a group conditions on an identical prompt \(s_0\); in physical control, trajectories branch irreversibly into distinct states the instant turn~0 executes, and \metric{LONG_FIRST_TURN_GRASP} of failed long-horizon rollouts already execute a valid turn-0 grasp. Aligning zero-sum contrast strictly at shared \(s_0\), gating post-branching reinforcement to Pareto-clean wins, and balancing thought--action gradients restores unbiased physical credit while reducing \emph{identically} to standard text GRPO when \(T=1\), unifying general reasoning and physical control under one post-training rule.

We introduce \textbf{Phycoder}, a \emph{physical coding model} designed to realize a stronger, more efficient native closed-loop robot-use agent, trained directly from Base using \textbf{SPARK}, our end-to-end robot-use reinforcement learning framework. Rather than emitting verbose, myopic single-step commands over an unbounded chat transcript, Phycoder treats robot control as closed-loop physical coding. At each turn, illustrated in Figure~\ref{fig:teaser}, it deliberates in native \texttt{<think>} over live visual state and verified physical receipts to synthesize structured, executable multi-waypoint 6-DoF motion chunks directly in the robot's native URDF base frame, learning directly from binary simulation outcomes with zero demonstrations, zero external 3D tools, and zero manual task curriculum across all 40 LIBERO tasks from Step~0. Together, Phycoder and SPARK advance native robot-use RL along three coupled axes:
\begin{itemize}
\setlength{\itemsep}{2pt}
\setlength{\topsep}{2pt}
\item \textbf{Physical Coding via Markovian Memory and Action Chunking.} Phycoder decouples reasoning depth from history length using a constant \(\mathcal{O}(1)\) Markov prompt below \(14\text{k}\) tokens with \metric{MARKORL_OVERFLOW} overflow. The prompt carries live dual-view RGB frames, proprioception, and verified post-action receipts that serve as the physical counterpart to execution feedback in code agents, paired with executable multi-waypoint 6-DoF robot chunks. Restricting memory strictly to observed receipts eliminates premature completion claims at \metric{MARKORL_PREM_MEM_PCT} and completes robot tasks in \metric{MARKORL_BEST_ROUNDS} rounds per win, running \metric{MARKORL_ROUNDS_COMPRESSION} faster than PEAR's \metric{PEAR_ROUNDS_MEAN} rounds.
\item \textbf{SPARK Credit Assignment via SA-HDPO and 50/50 Thought--Action Balance.} Resolving branching-state credit asymmetry, SPARK's state-aligned horizon-decoupled policy optimization (SA-HDPO) enforces variance-normalized zero-sum contrast at shared \(t=0\) and gates \(t\ge 1\) reinforcement exclusively to clean Pareto-efficient wins under a credit-conserving multiplier, eliminating destructive negative tail gradients. Per-turn thought--action decomposition (TAD) rebalances sparse robot coordinates, which account for roughly 13.4\% of generated tokens, to receive exact \metric{TAD_ACTION_SHARE_TARGET} gradient mass without drowning in \texttt{<think>} prose. Paired with an adaptive forward-KL reference anchor, Phycoder maintains stable policy entropy throughout training while accelerating learner update throughput by \metric{PARETO_GATE_TRAIN_SPEEDUP}.
\item \textbf{End-to-End RL Scaling via SPARK's Asynchronous Frontier Engine.} Combining saturated frontier sampling with \metric{FRONTIER_NOISE_RATIO} near-dead noise suppression, dispatch-ordered queuing with \metric{BIRTH_ORDER_LONG_ADMISSION_GAIN} higher long-horizon intake, and verified frontier self-replay (VFSR), SPARK trains Phycoder jointly across all 40 LIBERO tasks from Step~0 under pure-URDF kinematics from \metric{MARKORL_BASE_FIXED200_1D} to \metric{MARKORL_BEST_FIXED200_1D} in \metric{MARKORL_COMPUTE_H100} H100 GPU-hours. Phycoder surpasses PEAR's \metric{PEAR_LIBERO} at \metric{PEAR_LIBERO_H100_CLEAN} H100 GPU-hours using \metric{COMPUTE_GAIN_LIBERO} less LIBERO compute, leads Goal by 8.6 percentage points and Spatial by 1.7 percentage points, outperforms PEAR zero-shot on LIBERO-Pro at \OODProSpark{} versus \metric{PEAR_PRO} and on LIBERO-Plus at \OODPlusSpark{} versus \OODPlusPear{} with \OODInitSpark{} versus \metric{PEAR_PLUS_INITIAL_STATE} under initial-state shifts, unlocks \metric{MARKORL_THINK_EP_SPAN} emergent \texttt{<think>} scaling, and drives late-stage plasticity on hard multi-stage tasks with zero forgetting.
\end{itemize}

\section{Why Naive Multi-Turn Robot RL Is Inefficient}
\label{sec:motivation}

\begin{figure}[t]
  \centering
  \includegraphics[width=\textwidth]{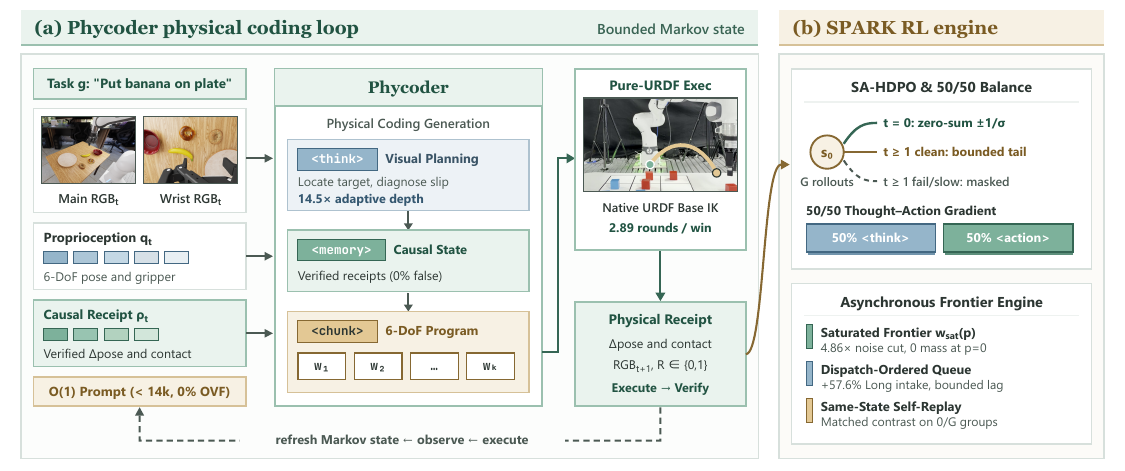}
  \vskip -0.04in
  \caption{\textbf{Overview of the Phycoder physical coding loop and SPARK reinforcement learning engine.} \emph{Panel a:} At each turn, Phycoder reads only live Main and Wrist RGB views, proprioception \(q_t\), and verified post-action receipts \(\rho_t\) inside a constant \(\mathcal{O}(1)\) prompt below \(14\text{k}\) tokens. Acting as a physical coding model, it deliberates in \texttt{<think>}, updates strictly post-action causal memory with \metric{MARKORL_PREM_MEM_PCT} premature claims, and synthesizes an executable 6-DoF waypoint chunk executed directly in the native URDF base frame to return measured physical receipts. \emph{Panel b:} SPARK trains Phycoder through SA-HDPO shared-start contrast, 50/50 thought--action gradient balance, saturated frontier sampling \(w_{\mathrm{sat}}(p)\), dispatch-ordered asynchronous queuing, and same-state self-replay.}
  \label{fig:method}
\end{figure}

Existing robot-use pipelines fail to achieve both high compute efficiency and intact native reasoning because they violate two first-principles properties of embodied control: first, \emph{deliberation depth} is a per-turn visual-reasoning quantity whereas \emph{transcript length} is an avoidable history artifact; second, \emph{physical rollouts branch irreversibly after turn~0}, breaking the shared-state symmetry assumed by text-domain group RL~\citep{shao2024deepseekmath,guo2025r1}. Ignoring these two properties creates four concrete fault lines that motivate the \textbf{Phycoder} agent interface and the \textbf{SPARK} reinforcement learning framework shown in Figure~\ref{fig:method}.

\textbf{1. Conflating reasoning depth with visual history blow-up.}
Single-step language actions invoke the VLM nearly twenty times per robot episode, averaging \metric{PEAR_ROUNDS_MEAN} rounds in PEAR~\citep{pear2026}, re-encoding stale frames until mean trajectories reach \metric{PEAR_TOKENS_MEAN} tokens and saturate a \metric{PEAR_CONTEXT_SIZE} window on \metric{PEAR_LIBERO_LONG_OVERFLOW} of LIBERO-Long and \metric{PEAR_ROBODOJO_OVERFLOW} of RoboDojo trials. Turning off \texttt{<think>} to hide this cost forfeits closed-loop recovery and damages general embodied reasoning, whereas allowing free-form memory prior to action execution invites hallucinated completion claims before physical contact occurs.

\textbf{2. Branching-state credit asymmetry.}
In single-turn math or code RL, every rollout in a group conditions on the identical prompt \(s_0\), so zero-mean group normalization cancels shared state value \(V(s_0)\) exactly. In multi-turn robot control, rollouts share an identical visual state \emph{only at turn \(t=0\)} and diverge into distinct physical states \(s_{i,t}\) thereafter. Auditing failed LIBERO-Long rollouts reveals that \metric{LONG_FIRST_TURN_GRASP} actually execute a valid first-turn grasp before failing during a later subtask. Broadcasting negative trajectory advantages across \(t\ge 1\) destroys valid early grasps, while reinforcing meandering long wins floods gradients with noisy wandering tokens.

\textbf{3. Thought--action gradient imbalance.}
Preserving native \texttt{<think>} traces is vital for spatial reasoning and slip recovery, yet empirical traces show that reasoning prose consumes \metric{TAD_THINK_SHARE_RANGE} of generated tokens, averaging \metric{TAD_THINK_SHARE}, while the executable 6-DoF robot coordinate payload occupies roughly 13.4\%. Under uniform token averaging, nearly nine-tenths of every policy gradient step adjusts verbal style rather than robot control accuracy.

\textbf{4. Asynchronous long-horizon starvation and sparse-win deadlocks.}
Standard completion-ordered FIFO asynchronous queues allow fast single-stage tasks to fill batches while slower multi-stage robot rollouts are crowded out. Meanwhile, singular square-root frontier sampling over-allocates rollouts to near-dead fluke tasks, whereas genuine hard tasks below 10\% success repeatedly produce all-zero \(0/G\) groups that yield zero learning gradient.

\section{Phycoder and the SPARK RL Framework}
\label{sec:method}

We build \textbf{Phycoder} as a \emph{physical coding model} for native robot-use control by pairing a bounded Markovian closed-loop execution interface with \textbf{SPARK}, a unified end-to-end robot-use reinforcement learning framework that resolves all four efficiency bottlenecks while preserving the pretrained VLM architecture and native \texttt{<think>} interface. Just as software coding agents synthesize structured code and iterate on test execution feedback, Phycoder compiles live visual-proprioceptive state into executable 6-DoF motion chunks and replans from verified physical execution receipts.

\subsection{Phycoder as a Physical Coding Model: Markovian Memory and Action Chunking}
\label{sec:markov}

Phycoder decouples per-turn deliberation depth from cross-turn transcript length by formulating closed-loop manipulation as an \(\mathcal{O}(1)\)-context Markov decision process. At turn \(t\), Phycoder's prompt \(s_t = (I^{\mathrm{main}}_t, I^{\mathrm{wrist}}_t, q_t, \rho_t, I^{\mathrm{anchor}}_0)\) includes only live external and wrist RGB frames, robot end-effector pose and gripper state \(q_t\), an optional fixed initial anchor view, and a bounded text ledger \(\rho_t\) of prior simulator-verified execution receipts. Discarding stale intermediate images and thoughts keeps context flat across arbitrary horizons below \(14\text{k}\) tokens, peaking at \metric{MARKORL_PEAK_PROMPT_K} with \metric{MARKORL_OVERFLOW} overflow.

\textbf{Causal memory ordering and pure-URDF physical coding.}
Every Phycoder completion follows a strict causal physical-coding layout: native \texttt{<think>} reasoning, a compact memory slot restricted solely to summarize \emph{already-executed} receipts in \(\rho_t\) that starts empty at \(t=0\), and an executable continuous multi-waypoint 6-DoF action chunk \(a_t = [(x_1,y_1,z_1,g_1),\ldots,(x_K,y_K,z_K,g_K)]\). Extending action chunking~\citep{zhao2023act,chi2023diffusion} into native physical coding on a general reasoning VLM, Phycoder compiles and executes \(a_t\) directly in the robot's native URDF base frame via inverse kinematics with zero privileged tabletop priors. The environment then returns measured displacement \(\Delta\mathrm{pose}\), gripper state, contact indicators, and \(\mathrm{RGB}_{t+1}\), which append to \(\rho_{t+1}\) to close the loop. Predicting coherent motion segments compresses successful episodes from \metric{PEAR_ROUNDS_MEAN} turns to \metric{MARKORL_BEST_ROUNDS} rounds, running \metric{MARKORL_ROUNDS_COMPRESSION} faster and solving over half of winning episodes in a single continuous chunk while retaining full multi-turn recovery when contact fails.

\subsection{SPARK Optimization: SA-HDPO and 50/50 Thought--Action Balance}
\label{sec:sahdpo}

\begin{figure}[t]
  \centering
  \includegraphics[width=\textwidth]{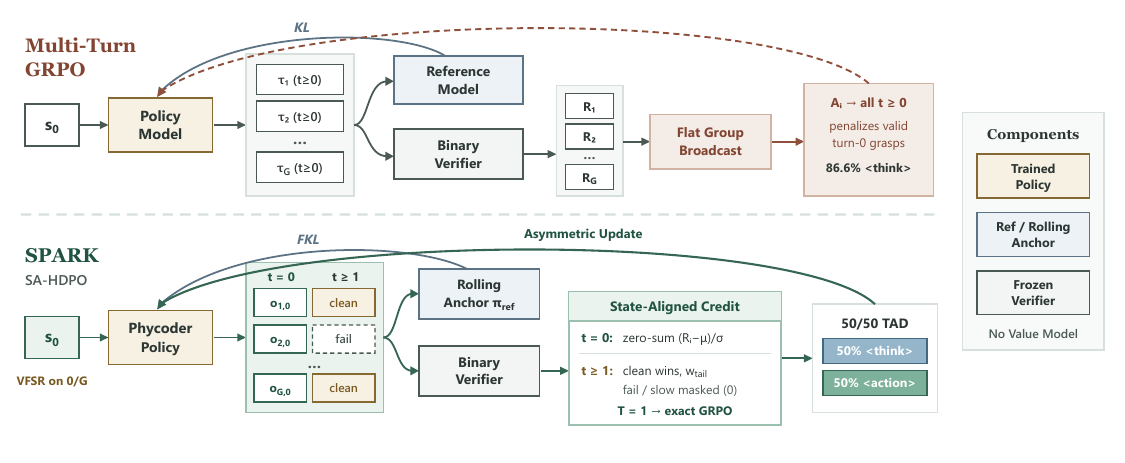}
  \vskip -0.04in
  \caption{\textbf{Algorithmic comparison between standard multi-turn GRPO and SPARK.} \emph{Top:} Broadcasting a single trajectory-level advantage uniformly across all turns penalizes valid early grasps on diverged trajectories and leaves reasoning prose dominating gradient mass. \emph{Bottom:} SPARK removes the value model while aligning zero-sum group contrast strictly at shared \(s_0\), masking failed or meandering post-branching tails, applying credit-conserving weights to Pareto-clean wins, balancing every active turn 50/50 between \texttt{<think>} and action tokens, and regularizing against an adaptive rolling anchor.}
  \label{fig:spark_alg}
\end{figure}

To train Phycoder directly from binary outcomes, SPARK operates over groups of \(G\) robot rollouts \(\{\tau_i\}_{i=1}^G\) launched from identical initial state \(s_0\) with binary terminal rewards \(R_i \in \{0,1\}\), turn counts \(T_i \ge 1\), win count \(k = \sum_{i=1}^G R_i\), mean \(\mu_g = k/G\), and standard deviation \(\sigma_g = \sqrt{\mu_g(1-\mu_g)}\), as contrasted with standard multi-turn GRPO in Figure~\ref{fig:spark_alg}.

\textbf{State-aligned branching credit.}
In any mixed group with \(0 < k < G\), all \(G\) rollouts observe the exact same state \(s_0\) at turn \(t=0\). SPARK therefore assigns standard variance-normalized zero-sum credit at \(t=0\):
\begin{equation}
  A_{i,0} = \frac{R_i - \mu_g}{\sigma_g}, \qquad \sum_{i=1}^G A_{i,0} = 0 .
  \label{eq:sa_t0}
\end{equation}
For diverged post-branching turns \(t \ge 1\), SA-HDPO sets \(A_{i,t} = 0\) on failed rollouts where \(R_i = 0\) to avoid corrupting valid early grasps, and gates winning tails to clean trajectories satisfying a group-adaptive Pareto horizon tolerance \(T_i \le H_g(T_{\min})\) anchored to the group's shortest success \(T_{\min} = \min_{i: R_i=1} T_i\):
\begin{equation}
  A_{i,t} = \mathbf{1}[R_i=1 \wedge T_i \le H_g(T_{\min})]\, \frac{1-\mu_g}{\sigma_g}\, w_{\mathrm{tail}}(T_i, T_{\min}),
  \label{eq:sa_tail}
\end{equation}
where the credit-conserving tail weight takes the normalized form \(w_{\mathrm{tail}}(T_i, T_{\min}) = \phi(T_{\min}/T_i)\frac{\max(1, T_{\min}-1)}{\max(1, T_i-1)}\) for a monotonic decay factor satisfying \(\phi(1)=1\) and \(\phi(u)\in(0,1)\) whenever \(u<1\).

\begin{proposition}[Single-Turn Equivalence and Tail Credit Conservation]
\label{prop:sa_hdpo}
First, when \(T_i = 1\) for all \(i\), Eqs.~\eqref{eq:sa_t0} and~\eqref{eq:sa_tail} reduce identically to standard variance-normalized GRPO. Second, a sole breakthrough success with \(k=1\) and \(T_i = T_{\min}\) always passes the horizon gate \(T_i \le H_g(T_{\min})\) with unit tail weight \(w_{\mathrm{tail}} = 1\). Third, for any slower multi-win trajectory with \(T_i > T_{\min} \ge 2\), the summed post-branching credit strictly satisfies \((T_i - 1)w_{\mathrm{tail}}(T_i, T_{\min}) < T_{\min} - 1\), bounding slower wins below the shortest success.
\end{proposition}

\textbf{50/50 thought--action decomposition and adaptive anchor.}
Within each active turn containing reasoning tokens and action-and-memory tokens, SPARK applies bounded inverse-share token weighting across the two spans so that reasoning and executable action tokens receive equal per-turn gradient mass. This inverse-share balance counteracts the empirical \metric{TAD_THINK_SHARE} thought share and restores exact \metric{TAD_ACTION_SHARE_TARGET} action gradient mass without penalizing Phycoder's deep reasoning. SPARK updates Phycoder with asymmetric clipped policy ratios~\citep{yu2025dapo} and adaptive forward-KL regularization against a rolling reference anchor that advances automatically as policy divergence grows.

\subsection{SPARK Asynchronous Frontier Engine}
\label{sec:engine}

Training Phycoder jointly from Step~0 across 40 robot tasks without curricula relies on three lightweight scheduling and bootstrapping rules inside SPARK.

\textbf{Saturated frontier sampling.}
Let \(\hat{p}_\tau \in [0,1]\) be the exponentially weighted on-policy success estimate for task \(\tau\), and let \(A_G(p) = 1 - p^G - (1-p)^G\) denote the mixed-group probability. Replacing singular \(\sqrt{A_G(p)}\) with a smooth, bounded saturated frontier weighting \(w_{\mathrm{sat}}(p)\) combined with a small uniform exploration floor assigns exact zero active weight to unsolved tasks at \(p=0\) and mastered tasks at \(p=1\), while suppressing near-dead sampling noise at \(p=0.001\) by \metric{FRONTIER_NOISE_RATIO}.

\textbf{Dispatch-ordered queuing and verified frontier self-replay.}
To keep Phycoder inference workers saturated while the SPARK learner updates, in-flight rollout groups enter subsequent batches up to a bounded off-policy staleness budget. Admitting buffered candidates by \emph{dispatch birth order} rather than FIFO completion prevents fast single-stage tasks from starving multi-stage trajectories, increasing LIBERO-Long admission by \metric{BIRTH_ORDER_LONG_ADMISSION_GAIN} while keeping suite skew below 2\%. For sparse-win frontier tasks, SPARK maintains a self-produced ring buffer \(\mathcal{B}_{\mathrm{win}}[(\tau, s_0)]\) storing Phycoder's shortest verified wins strictly on training initial states disjoint from held-out evaluation starts, prioritizing buffered states by their estimated all-failure probability. Whenever an on-policy group yields \(0/G\), SPARK first updates \(\hat{p}_\tau\) with the raw failure outcome, then substitutes one stored same-state win under strict replay caps to form a matched contrast group, and realigns stale log-probabilities under current step-start weights so every replayed token enters at exact unit importance ratio at the start of each policy update.

\section{Experiments}
\label{sec:experiments}

\begin{table}[t]
\centering
\footnotesize
\renewcommand{\arraystretch}{1.24}
\setlength{\tabcolsep}{3.8pt}
\caption{\textbf{Zero-demonstration native robot-use RL on LIBERO and zero-shot OOD transfer on Base.} All models train on binary simulator rewards with zero human or teacher demonstrations, raw RGB inputs, and preserved \texttt{<think>} reasoning. Trained across all 40 tasks jointly from Step~0 via \textbf{SPARK} in the native URDF base frame, \textbf{Phycoder} surpasses PEAR on nominal LIBERO at \metric{MARKORL_BEST_FIXED200_1D} versus \metric{PEAR_LIBERO}, on LIBERO-Pro at \OODProSpark{} versus \metric{PEAR_PRO}, and on LIBERO-Plus at \OODPlusSpark{} versus \OODPlusPear{}, while using \metric{COMPUTE_GAIN_LIBERO} less LIBERO compute, \metric{MARKORL_ROUNDS_COMPRESSION} fewer rounds, and \metric{MARKORL_OVERFLOW} context overflow.}
\label{tab:main}
\resizebox{\textwidth}{!}{%
\begin{tabular}{@{}lcccc ccccc cc ccc@{}}
\toprule
 & \multicolumn{4}{c}{\textbf{Training Protocol}} & \multicolumn{5}{c}{\textbf{Nominal LIBERO, \%}} & \multicolumn{2}{c}{\textbf{Zero-Shot OOD, \%}} & \multicolumn{3}{c}{\textbf{Efficiency}} \\
\cmidrule(lr){2-5}\cmidrule(lr){6-10}\cmidrule(lr){11-12}\cmidrule(l){13-15}
\textbf{Model} & Zero & Zero & Pure & Native & Spatial & Object & Goal & Long & \textbf{Avg} & LIBERO- & LIBERO- & Rds/ & Ctx. & LIBERO \\
 & Demo & Curr. & RGB & \texttt{<think>} & & & & & & Pro & Plus & Win & OVF & H100-h \\
\midrule
PEAR~\citep{pear2026} & \yespill & \nopill[\(^{*}\)] & \yespill & \yespill & 85.8 & \textbf{97.0} & 61.4 & \textbf{53.2} & 74.4 & 62.1 & 62.2 & 19.7 & 33.0\%\(^\S\) & 33k \\
\rowcolor{SparkMint}\textbf{Phycoder} & \yespill & \yespill & \yespill & \yespill & \textbf{87.5} & 95.0 & \textbf{70.0} & 47.5 & \textbf{75.0} & \textbf{62.4} & \textbf{72.5} & \textbf{2.89} & \textbf{0.0\%} & \textbf{3.1k} \\
\bottomrule
\end{tabular}}
\vskip 2.5pt
{\raggedright\scriptsize \(^{*}\)PEAR withholds LIBERO-Long during Stage~1.\quad \(^\S\)Overflow rate on LIBERO-Long; 68.5\% on RoboDojo.\par}
\end{table}

We evaluate \textbf{Phycoder} and the \textbf{SPARK} reinforcement learning framework end-to-end across all 40 tasks of the LIBERO robot manipulation benchmark~\citep{liu2023libero}, trained directly from Base~\citep{qwen2026model} with zero human or teacher demonstrations, zero external 3D perception tools, zero manual task curriculum, and execution directly in the robot's native URDF base frame.

\subsection{Experimental Protocol}
\label{sec:setup}

SPARK trains Phycoder across all four LIBERO suites, namely Spatial, Object, Goal, and Long comprising 40 tasks in total, jointly from Step~0 using only binary simulator success predicates with zero intermediate reward shaping. Checkpoints are evaluated on a fixed held-out set of initial states strictly disjoint from the training initial-state pool across all four suites, scored by equal-suite macro average. Unbiased task progress is tracked via exponentially weighted on-policy success rates updated solely from raw on-policy outcomes prior to any self-replay synthesis, and wall-clock training compute is normalized to H100 GPU-hours by dense BF16 throughput.

\begin{figure}[t]
  \centering
  \includegraphics[width=\textwidth]{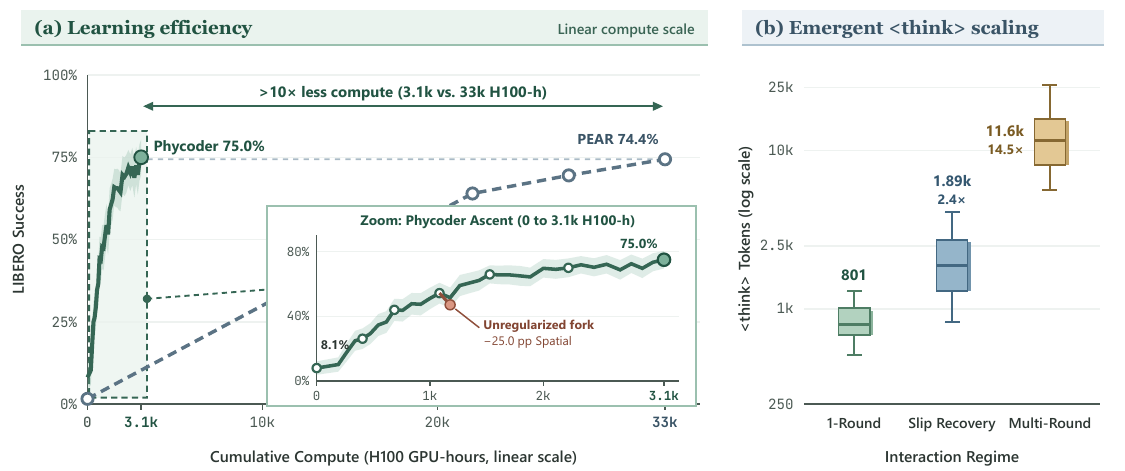}
  \vskip -0.04in
  \caption{\textbf{From-zero SPARK learning efficiency and Phycoder's emergent native \texttt{<think>} scaling.} \emph{Panel a:} Plotted across a linear H100 GPU-hour compute axis with a bottom-right zoom inset spanning 0 to 3.1k H100 GPU-hours, SPARK trains Phycoder across all 40 LIBERO tasks jointly from Step~0 in the native URDF base frame, climbing steeply from \metric{MARKORL_BASE_FIXED200_1D} to \metric{MARKORL_BEST_FIXED200_1D} in \metric{MARKORL_COMPUTE_H100} H100 GPU-hours and surpassing PEAR's \metric{PEAR_LIBERO} at \metric{PEAR_LIBERO_H100_CLEAN} H100 GPU-hours with \metric{COMPUTE_GAIN_LIBERO} less LIBERO compute. An unregularized frontier fork in coral inside the zoom inset triggers a 25.0-percentage-point Spatial collapse. \emph{Panel b:} Inside a flat prompt below \(14\text{k}\) tokens with \metric{MARKORL_OVERFLOW} overflow, Phycoder spontaneously expands \texttt{<think>} from \metric{MARKORL_THINK_1R_MED} median tokens on 1-round grasps to \metric{MARKORL_THINK_REC_TURN_K}, a \metric{MARKORL_THINK_REC_RATIO_1D} increase during closed-loop slip recovery, and \metric{MARKORL_THINK_4P_K}, a \metric{MARKORL_THINK_EP_SPAN} expansion across multi-round long-horizon tasks.}
  \label{fig:results}
\end{figure}

\subsection{Main LIBERO Results and SPARK Compute Efficiency}
\label{sec:main_results}

Table~\ref{tab:main} and Figure~\ref{fig:results} compare Phycoder directly against PEAR on the identical Base backbone under zero-demonstration native robot-use RL. Starting from \metric{MARKORL_BASE_FIXED200_1D}, SPARK trains Phycoder to \textbf{\metric{MARKORL_BEST_FIXED200_1D}} in \textbf{\metric{MARKORL_COMPUTE_H100} H100 GPU-hours}.

\textbf{Over \(10\times\) compute compression and \(6.8\times\) faster execution.}
Phycoder surpasses PEAR's \metric{PEAR_LIBERO} LIBERO average while SPARK spends \textbf{\metric{MARKORL_COMPUTE_H100} versus \metric{PEAR_LIBERO_H100_CLEAN} H100 GPU-hours} on LIBERO, cutting LIBERO compute by \textbf{\metric{COMPUTE_GAIN_LIBERO}}. Continuous multi-waypoint physical coding collapses Phycoder's mean successful episode length from PEAR's \metric{PEAR_ROUNDS_MEAN} turns to \textbf{\metric{MARKORL_BEST_ROUNDS} rounds per win}, running \metric{MARKORL_ROUNDS_COMPRESSION} faster while bounding peak prompt length to \metric{MARKORL_PEAK_PROMPT_K} tokens with \metric{MARKORL_OVERFLOW} context overflow, compared to PEAR's \metric{PEAR_LIBERO_LONG_OVERFLOW} overflow on LIBERO-Long and \metric{PEAR_ROBODOJO_OVERFLOW} on RoboDojo at \metric{PEAR_CONTEXT_SIZE}.

\textbf{Suite leadership under zero curriculum and contrast with teacher distillation.}
On reasoning-intensive suites, Phycoder leads PEAR by \textbf{8.6 percentage points} on Goal at \metric{MARKORL_BEST_GOAL} versus \metric{PEAR_LIBERO_GOAL} and by \textbf{1.7 percentage points} on Spatial at \metric{MARKORL_BEST_SPATIAL} versus \metric{PEAR_LIBERO_SPATIAL}. It also achieves \metric{MARKORL_BEST_OBJECT} on Object. Trained across all 40 robot tasks jointly from Step~0 via SPARK without Stage-1 task withholding, Phycoder lifts LIBERO-Long directly from 0.0\% to \metric{MARKORL_BEST_LONG} and outscores PEAR overall in less than one-tenth of the LIBERO GPU-hours. In contrast, teacher-distilled pipelines such as Fast-RUA~\citep{fastrua2026} rely on \metric{FASTRUA_TEACHER_TRAJECTORIES} closed-source teacher trajectories, external 3D RGB-D tools, and disabling \texttt{<think>}, which loses 4.25 percentage points on ERQA and degrades to \metric{FASTRUA_DIRECT_TOKENS} tokens, \metric{FASTRUA_DIRECT_SECONDS}s per step, and \metric{FASTRUA_DIRECT_ROBOLAB} RoboLab generalization without teacher SFT. SPARK instead bootstraps Phycoder directly from binary outcomes while retaining native reasoning. As detailed in Appendix~\ref{app:warm_start}, continued online SPARK scaling on a warm-started Phycoder checkpoint reaches \metric{WARM_STD2000} on the Standard LIBERO benchmark, gains \metric{WARM_TABLE6_GAIN} across nine general reasoning benchmarks, and transfers zero-shot to unseen bimanual control from \metric{WARM_TWOARMLIFT_BASE} to \metric{WARM_TWOARMLIFT_FINAL}.

\begin{figure}[t]
  \centering
  \includegraphics[width=\textwidth]{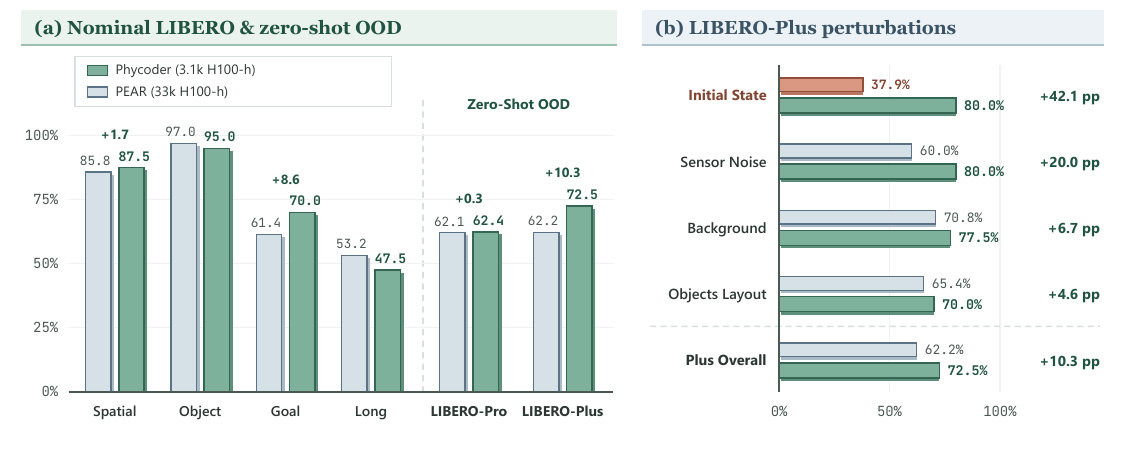}
  \vskip -0.04in
  \caption{\textbf{Phycoder suite performance and zero-shot out-of-distribution robustness on LIBERO-Pro and LIBERO-Plus.} \emph{Panel a:} Grouped comparison of Phycoder trained via SPARK in \metric{MARKORL_COMPUTE_H100} H100 GPU-hours across the four nominal LIBERO suites plus LIBERO-Pro~\citep{zhou2025liberopro} at \OODProSpark{} versus \metric{PEAR_PRO} and LIBERO-Plus~\citep{fei2026liberoplus} at \OODPlusSpark{} versus \OODPlusPear{} against PEAR~\citep{pear2026}. \emph{Panel b:} Core LIBERO-Plus physical and scene perturbation axes alongside overall accuracy. Whereas PEAR collapses by 36.5 percentage points to \metric{PEAR_PLUS_INITIAL_STATE} under Initial-State shifts, closed-loop Markovian replanning lifts Phycoder to \textbf{\OODInitSpark{}} for a \textbf{42.1-percentage-point} lead, \textbf{80.0\%} under Sensor Noise for a \textbf{20.0-percentage-point} gain, and \textbf{\OODPlusSpark{}} overall.}
  \label{fig:ood}
\end{figure}

\subsection{Out-of-Distribution Robustness on LIBERO-Pro and LIBERO-Plus}
\label{sec:ood}

A central test of native robot-use agents is whether manipulation policies trained strictly from visual feedback remain resilient under unseen scene perturbations, object restyling, reworded instructions, and shifted initial poses~\citep{zhou2025liberopro,fei2026liberoplus}. Whereas full-history policies condition on long transcripts tied to memorized rollout sequences, causing PEAR to drop by 36.5 percentage points on LIBERO-Plus Initial-State shifts from \metric{PEAR_LIBERO} nominal down to \metric{PEAR_PLUS_INITIAL_STATE}, Phycoder replans directly from live dual-view RGB observations and verified physical receipts at every turn. \OODStatusParagraph

\subsection{Emergent Native \texorpdfstring{\texttt{<think>}}{<think>} Scaling and Entropy Stability}
\label{sec:think}

Unlike distillation-first pipelines that turn off \texttt{<think>}~\citep{fastrua2026}, decoupling deliberation depth from transcript length in SPARK allows Phycoder to retain native reasoning with zero length penalties or difficulty labels. Auditing Phycoder's winning evaluation episodes in Figure~\ref{fig:results} reveals strong emergent test-time compute allocation:
\begin{itemize}
\setlength{\itemsep}{1.5pt}
\setlength{\topsep}{1.5pt}
\item \textbf{Concise single-chunk grasps:} Over half of Phycoder's wins succeed in a single round using a median of just \textbf{\metric{MARKORL_THINK_1R_MED}} \texttt{<think>} tokens.
\item \textbf{Closed-loop slip recovery:} When an initial grasp misses and the robot enters a corrective turn at \(t\ge 1\), Phycoder expands per-turn reasoning by \textbf{\metric{MARKORL_THINK_REC_RATIO_1D}} to \textbf{\metric{MARKORL_THINK_REC_TURN_K}} median tokens to diagnose the visual discrepancy from the post-action receipt and replan.
\item \textbf{Multi-round long-horizon deliberation:} Across multi-stage episodes requiring four or more rounds, cumulative reasoning scales smoothly to \textbf{\metric{MARKORL_THINK_4P_K}} median tokens, realizing a \textbf{\metric{MARKORL_THINK_EP_SPAN}} emergent compute span inside a flat prompt window below \(14\text{k}\) tokens.
\end{itemize}
Throughout SPARK training, Phycoder maintains stable token entropy without collapse across adaptive reference updates.

\begin{figure}[t]
  \centering
  \includegraphics[width=\textwidth]{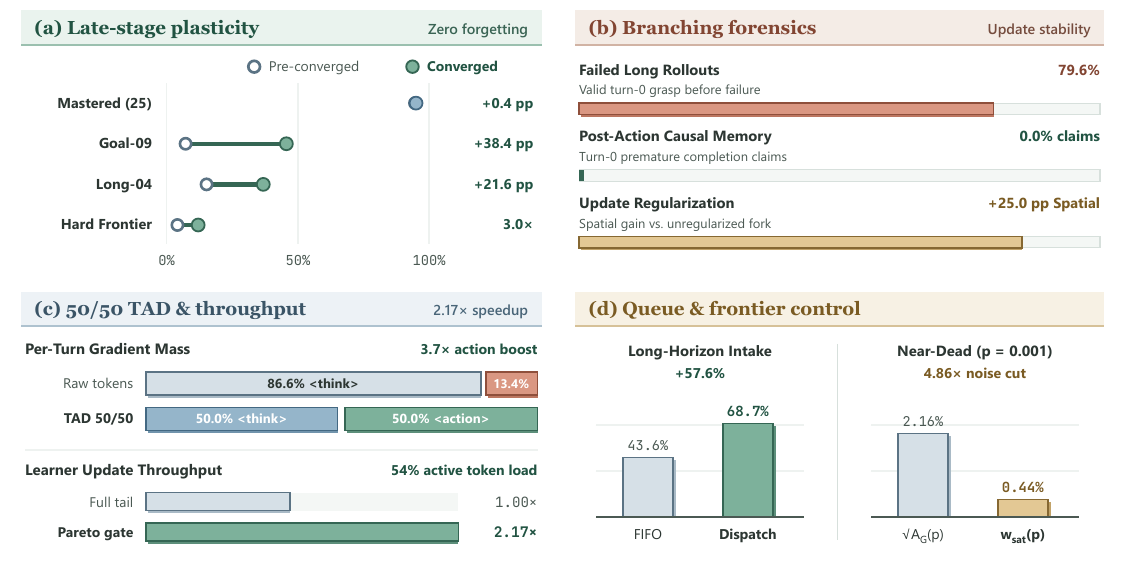}
  \vskip -0.04in
  \caption{\textbf{Controlled mechanism ablations and forensics across the SPARK RL framework.} \emph{Panel a, Late-Stage Plasticity Without Forgetting:} Even after Phycoder's 25 mastered tasks saturate near 95\%, continued SPARK updates drive sharp breakouts on hard multi-stage tasks, lifting \texttt{Goal-09} by 38.4 percentage points, \texttt{Long-04} by 21.6 percentage points, and the hard frontier by \(3.0\times\) while holding mastered tasks at 95.0\%. \emph{Panel b, Branching Forensics and Stability:} Auditing failed LIBERO-Long rollouts reveals \metric{LONG_FIRST_TURN_GRASP} valid turn-0 grasps, Phycoder's causal memory achieves \metric{MARKORL_PREM_MEM_PCT} turn-0 premature claims, and SPARK's variance-normalized regularization prevents the 25.0-percentage-point Spatial collapse of an unregularized fork. \emph{Panel c, 50/50 TAD and Throughput:} Inverse-share weighting lifts action gradient mass \(3.7\times\) from 13.4\% to exact \metric{TAD_ACTION_SHARE_TARGET}, while Pareto clean-tail gating raises SPARK learner update throughput from \(1.00\times\) to \metric{PARETO_GATE_TRAIN_SPEEDUP} at 54\% active token load. \emph{Panel d, Queue and Frontier Control:} Dispatch-ordered queuing boosts LIBERO-Long admission by \metric{BIRTH_ORDER_LONG_ADMISSION_GAIN} from 43.6\% to 68.7\%, and saturated \(w_{\mathrm{sat}}\) suppresses near-dead noise at \(p=0.001\) by \metric{FRONTIER_NOISE_RATIO} with zero active mass at \(p=0\).}
  \label{fig:ablations}
\end{figure}

\subsection{Controlled SPARK Mechanism Ablations}
\label{sec:ablations}

Figure~\ref{fig:ablations} isolates every component of SPARK during Phycoder training through live forks, matched rollout streams, and trajectory forensics.

\textbf{Late-stage plasticity without forgetting.}
A classic failure mode of multi-task robot RL is that once easy tasks saturate, further updates either stagnate on hard long-horizon tasks or overwrite mastered skills. Tracking unbiased on-policy success across late-stage convergence in Figure~\ref{fig:ablations} demonstrates that SPARK's SA-HDPO paired with same-state self-replay sustains high plasticity on Phycoder's hard frontier, lifting \texttt{Goal-09} by 38.4 percentage points, \texttt{Long-04} by 21.6 percentage points, and the hard frontier \(3.0\times\) even while the 25 mastered tasks are already saturated near 95\%, ending at \textbf{95.0\%} with zero catastrophic forgetting.

\textbf{Branching forensics, 50/50 TAD balance, and \(2.17\times\) learner throughput.}
Trajectory audits confirm why naive episode-level RL fails. In Figure~\ref{fig:ablations}, \textbf{\metric{LONG_FIRST_TURN_GRASP}} of failed LIBERO-Long episodes execute a valid first-turn grasp before failing later, whereas Phycoder's post-action causal memory eliminates turn-0 premature completion claims at \textbf{\metric{MARKORL_PREM_MEM_PCT}}, and SPARK's variance-normalized conservative updates prevent the \textbf{25.0-percentage-point} Spatial collapse observed on an unregularized live frontier fork in Figure~\ref{fig:results}. Because native reasoning accounts for \metric{TAD_THINK_SHARE} of Phycoder's generated tokens, uniform weighting leaves robot coordinates with only 13.4\% of gradient mass; 50/50 TAD restores exact \textbf{\metric{TAD_ACTION_SHARE_TARGET}} action gradient mass, a \(3.7\times\) boost. Simultaneously, Pareto clean-tail gating filters meandering trajectories while preserving 100\% of sole breakthrough wins, raising SPARK learner update throughput from \(1.00\times\) to \textbf{\metric{PARETO_GATE_TRAIN_SPEEDUP}} while reducing active backward token load to 54\%.

\textbf{Dispatch-ordered queuing and saturated frontier sampling.}
On matched rollout streams at an identical staleness cap with suite skew below 2\%, dispatch-order admission increases LIBERO-Long intake by \textbf{\metric{BIRTH_ORDER_LONG_ADMISSION_GAIN}} from 43.6\% to 68.7\%. Replacing \(\sqrt{A_G(p)}\) with \(w_{\mathrm{sat}}(p)\) cuts near-dead task noise at \(p=0.001\) by \textbf{\metric{FRONTIER_NOISE_RATIO}} from 2.16\% to 0.44\%, while assigning exact zero active weight to unsolved tasks at \(p=0\).

\section{Related Work}
\label{sec:related}

\textbf{Vision-language-action policies and action chunking.}
End-to-end visuomotor models such as RT-2~\citep{brohan2023rt2}, OpenVLA~\citep{kim2024openvla}, and \(\pi_0\)~\citep{black2025pi0} adapt multimodal backbones into dedicated robot action heads trained largely on human demonstrations. Action chunking~\citep{zhao2023act} and receding-horizon diffusion policies~\citep{chi2023diffusion} showed that predicting multi-step trajectory segments sharply curtails compounding errors. Phycoder brings action chunking directly into the native text-and-vision interface of a general reasoning VLM, framing robot control as \emph{physical coding} that synthesizes executable 6-DoF waypoint chunks without bespoke action heads or expert demonstrations.

\textbf{Robot-use reinforcement learning.}
Modern multimodal reasoning models~\citep{bai2025qwen25vl,yang2025qwen3,qwen2026model} enable general-purpose backbones to operate robots directly through language. PEAR~\citep{pear2026} pioneered online RL training of the same Base model on LIBERO~\citep{liu2023libero} and RoboDojo, but full-history transcripts incur \metric{PEAR_LIBERO_H100_CLEAN} H100 GPU-hours on LIBERO, manual curriculum staging, severe \metric{PEAR_CONTEXT_SIZE} overflow, and fragility on robustness benchmarks such as LIBERO-Pro~\citep{zhou2025liberopro} and LIBERO-Plus~\citep{fei2026liberoplus}. Fast-RUA~\citep{fastrua2026} improves inference latency via closed-source teacher distillation, external 3D RGB-D tools, and disabling \texttt{<think>}, degrading general embodied reasoning on ERQA~\citep{gemini2025erqa}. Whereas latent world models~\citep{liu2026criticjepa,su2026worldscapepolicy} such as DreamerV3~\citep{hafner2023dreamer} compress history into learned latent vectors, Phycoder achieves \(\mathcal{O}(1)\) Markov compression directly in natural visual-textual observations via simulator-verified execution receipts trained end-to-end with SPARK.

\textbf{Group RL, credit assignment, and self-replay.}
PPO~\citep{schulman2017ppo}, GRPO~\citep{shao2024deepseekmath,guo2025r1}, Dr.GRPO~\citep{liu2025drgrpo}, and DAPO~\citep{yu2025dapo} advanced single-turn reasoning RL over shared prompts~\citep{zhang2026rlcircuits}. SPARK extends group RL to branching physical robot trajectories via state-aligned turn-0 normalization, Pareto clean-tail gating, and 50/50 thought--action gradient balancing. Unlike off-policy replay in Self-Imitation Learning~\citep{oh2018sil}, Prioritized Experience Replay~\citep{schaul2016per}, and ReST-EM~\citep{singh2024restem}, SPARK pairs a stored self-produced Phycoder win with fresh on-policy failures from the identical initial state and realigns old log-probabilities under current weights so every replayed token starts at exact unit ratio at the start of each policy update.

\section{Conclusion}
\label{sec:conclusion}

We introduced \textbf{Phycoder}, a \emph{physical coding model} that realizes a stronger native closed-loop robot-use agent by compiling visual observations into executable 6-DoF motion chunks, trained directly from binary simulator outcomes via \textbf{SPARK}, our efficient end-to-end robot-use reinforcement learning framework, without human demonstrations, external 3D perception tools, manual curricula, or privileged tabletop priors. Pairing Phycoder's \(\mathcal{O}(1)\) Markovian causal memory and physical-coding action chunks with SPARK's state-aligned credit assignment, 50/50 thought--action gradient balancing, and asynchronous frontier engine resolves the context explosion, credit contamination, and long-horizon starvation of online robot RL.

Trained directly from Base via SPARK across all 40 LIBERO robot tasks from Step~0 under pure robot-base URDF kinematics, Phycoder rises from \metric{MARKORL_BASE_FIXED200_1D} to \metric{MARKORL_BEST_FIXED200_1D} in \metric{MARKORL_COMPUTE_H100} H100 GPU-hours. It surpasses PEAR's \metric{PEAR_LIBERO} at \metric{PEAR_LIBERO_H100_CLEAN} H100 GPU-hours with \metric{COMPUTE_GAIN_LIBERO} less LIBERO compute and \metric{MARKORL_ROUNDS_COMPRESSION} fewer rounds at \metric{MARKORL_BEST_ROUNDS} versus \metric{PEAR_ROUNDS_MEAN}, while maintaining \metric{MARKORL_OVERFLOW} overflow, \metric{MARKORL_PREM_MEM_PCT} premature memory claims, stable policy entropy, and \metric{MARKORL_THINK_EP_SPAN} emergent \texttt{<think>} adaptation. Evaluated zero-shot under distribution shift, Phycoder further achieves \OODProSpark{} on LIBERO-Pro and \OODPlusSpark{} on LIBERO-Plus, outperforming PEAR by 10.3 percentage points overall and by 42.1 percentage points under initial-state perturbations. Together, Phycoder and SPARK demonstrate that framing robot control as closed-loop physical coding over a flat visual-receipt prompt unifies general reasoning RL and physical robot control on frontier multimodal models.

\label{main:end}

\begingroup\small\setlength{\bibsep}{2pt}
\bibliography{spark_icml_refs}

\begin{thebibliography}{32}
\providecommand{\natexlab}[1]{#1}
\providecommand{\url}[1]{\texttt{#1}}
\expandafter\ifx\csname urlstyle\endcsname\relax
  \providecommand{\doi}[1]{doi: #1}\else
  \providecommand{\doi}{doi: \begingroup \urlstyle{rm}\Url}\fi

\bibitem[{DeepSeek-AI} et~al.(2025){DeepSeek-AI}, Guo, Yang, Zhang, Song, Zhang, Xu, Zhu, Ma, Wang, et~al.]{guo2025r1}
{DeepSeek-AI}, Daya Guo, Dejian Yang, Haowei Zhang, Junxiao Song, Ruoyu Zhang, Runxin Xu, Qihao Zhu, Shirong Ma, Peiyi Wang, et~al.
\newblock {DeepSeek-R1}: Incentivizing reasoning capability in {LLMs} via reinforcement learning.
\newblock arXiv:2501.12948, 2025.
\newblock URL \url{https://arxiv.org/abs/2501.12948}.

\bibitem[Yang et~al.(2025)Yang, Li, Yang, Zhang, Hui, Zheng, Yu, Gao, Huang, Lv, et~al.]{yang2025qwen3}
An~Yang, Anfeng Li, Baosong Yang, Beichen Zhang, Binyuan Hui, Bo~Zheng, Bowen Yu, Chang Gao, Chengen Huang, Chenxu Lv, et~al.
\newblock {Qwen3} technical report.
\newblock arXiv:2505.09388, 2025.
\newblock URL \url{https://arxiv.org/abs/2505.09388}.

\bibitem[Zhao et~al.(2025)Zhao, Wang, Fang, Gao, Man, Cui, Wang, Chen, Li, and Zhu]{zhao2025embodiedr}
Baining Zhao, Ziyou Wang, Jianjie Fang, Chen Gao, Fanhang Man, Jinqiang Cui, Xin Wang, Xinlei Chen, Yong Li, and Wenwu Zhu.
\newblock {Embodied-R}: Collaborative framework for activating embodied spatial reasoning in foundation models via reinforcement learning.
\newblock In \emph{Proceedings of the 33rd ACM International Conference on Multimedia}, pages 11071--11080, 2025.
\newblock \doi{10.1145/3746027.3755703}.
\newblock URL \url{https://doi.org/10.1145/3746027.3755703}.

\bibitem[Brohan et~al.(2023)Brohan, Brown, Carbajal, Chebotar, Chen, Choromanski, Ding, Driess, Dubey, Finn, et~al.]{brohan2023rt2}
Anthony Brohan, Noah Brown, Justice Carbajal, Yevgeny Chebotar, Xi~Chen, Krzysztof Choromanski, Tianli Ding, Danny Driess, Avinava Dubey, Chelsea Finn, et~al.
\newblock {RT-2}: Vision-language-action models transfer web knowledge to robotic control.
\newblock In \emph{Conference on Robot Learning}, 2023.
\newblock URL \url{https://arxiv.org/abs/2307.15818}.

\bibitem[Kim et~al.(2024)Kim, Pertsch, Karamcheti, Xiao, Balakrishna, Nair, Rafailov, Foster, Lam, Sanketi, et~al.]{kim2024openvla}
Moo~Jin Kim, Karl Pertsch, Siddharth Karamcheti, Ted Xiao, Ashwin Balakrishna, Suraj Nair, Rafael Rafailov, Ethan Foster, Grace Lam, Pannag Sanketi, et~al.
\newblock {OpenVLA}: An open-source vision-language-action model.
\newblock In \emph{Conference on Robot Learning}, 2024.
\newblock URL \url{https://arxiv.org/abs/2406.09246}.

\bibitem[Black et~al.(2025)Black, Brown, Driess, Esmail, Equi, Finn, Fusai, Groom, Hausman, Ichter, et~al.]{black2025pi0}
Kevin Black, Noah Brown, Danny Driess, Adnan Esmail, Michael Equi, Chelsea Finn, Niccolo Fusai, Lachy Groom, Karol Hausman, Brian Ichter, et~al.
\newblock $\pi_0$: A vision-language-action flow model for general robot control.
\newblock In \emph{Robotics: Science and Systems}, 2025.
\newblock URL \url{https://arxiv.org/abs/2410.24164}.

\bibitem[Tang et~al.(2026)Tang, Zhang, Guo, Zhao, Zhao, Li, Li, Zhao, Bian, Liu, and Han]{pear2026}
Jiaming Tang, Zhuoyang Zhang, Junxian Guo, Fangzhou Zhao, Yilong Zhao, Zekai Li, Xingyang Li, Yuyang Zhao, Song Bian, Zhijian Liu, and Song Han.
\newblock Training reasoning models in simulation to natively use real robots.
\newblock arXiv:2611.18562, version 2, 2026.
\newblock URL \url{https://arxiv.org/abs/2611.18562v2}.

\bibitem[Guo et~al.(2026)Guo, Yan, Zhong, Ban, Ji, Liu, Liu, Lu, Ma, Shi, Yang, Yuan, Zhou, Zhu, Li, and Chen]{fastrua2026}
Yanjiang Guo, Haodong Yan, Zhide Zhong, Tun Ban, Xiang Ji, Chenxin Liu, Yichen Liu, Qingzhou Lu, Yibo Ma, Chengming Shi, Qingyuan Yang, Puzhen Yuan, Shunkai Zhou, Xiang Zhu, Haoang Li, and Jianyu Chen.
\newblock {Fast-RUA}: Post-training a real-time robot-use agent.
\newblock arXiv:2612.06021, version 2, 2026.
\newblock URL \url{https://arxiv.org/abs/2612.06021v2}.

\bibitem[Zhang et~al.(2026{\natexlab{a}})Zhang, Liu, Wang, Jiang, Zheng, Du, Zhu, Zhang, Wen, Wang, Qi, Jin, Yue, Su, Wu, Xu, Gao, and Li]{zhang2026r2si}
Honglin Zhang, Xvyuan Liu, Zhaolu Wang, Wentao Jiang, Zhiheng Zheng, Yuwei Du, Chunjia Zhu, Zinuo Zhang, Changxi Wen, Shengyuan Wang, Xiaoqian Qi, Xin Jin, Zhaokun Yue, Haisheng Su, Wei Wu, Fengli Xu, Chen Gao, and Yong Li.
\newblock {$R^2$SI}: Recursive robot self-improvement for generalizable embodied agents.
\newblock arXiv:2612.11024, 2026{\natexlab{a}}.
\newblock URL \url{https://arxiv.org/abs/2612.11024}.

\bibitem[Fei et~al.(2026)Fei, Wang, Shi, Dai, Cai, Qian, Ji, He, Zhang, Fei, Fu, Gong, and Qiu]{fei2026liberoplus}
Senyu Fei, Siyin Wang, Junhao Shi, Zihao Dai, Jikun Cai, Pengfang Qian, Li~Ji, Xinzhe He, Shiduo Zhang, Zhaoye Fei, Jinlan Fu, Jingjing Gong, and Xipeng Qiu.
\newblock {LIBERO-Plus}: A progressive robustness benchmark for visual-language-action models.
\newblock In \emph{Proceedings of the IEEE/CVF Conference on Computer Vision and Pattern Recognition}, pages 38574--38583, 2026.
\newblock URL \url{https://openaccess.thecvf.com/content/CVPR2026/html/Fei_LIBERO-Plus_A_Progressive_Robustness_Benchmark_for_Visual-Language-Action_Models_CVPR_2026_paper.html}.

\bibitem[{Gemini Robotics Team} et~al.(2025){Gemini Robotics Team}, Abeyruwan, Ainslie, Alayrac, et~al.]{gemini2025erqa}
{Gemini Robotics Team}, Saminda Abeyruwan, Joshua Ainslie, Jean-Baptiste Alayrac, et~al.
\newblock Gemini robotics: Bringing {AI} into the physical world.
\newblock arXiv:2503.20020, 2025.
\newblock URL \url{https://arxiv.org/abs/2503.20020}.
\newblock Embodied reasoning benchmark (ERQA).

\bibitem[Shao et~al.(2024)Shao, Wang, Zhu, Xu, Song, Bi, Zhang, Zhang, Li, Wu, and Guo]{shao2024deepseekmath}
Zhihong Shao, Peiyi Wang, Qihao Zhu, Runxin Xu, Junxiao Song, Xiao Bi, Haowei Zhang, Mingchuan Zhang, Y.~K. Li, Y.~Wu, and Daya Guo.
\newblock {DeepSeekMath}: Pushing the limits of mathematical reasoning in open language models.
\newblock arXiv:2402.03300, 2024.
\newblock URL \url{https://arxiv.org/abs/2402.03300}.

\bibitem[Zhao et~al.(2023)Zhao, Kumar, Levine, and Finn]{zhao2023act}
Tony~Z. Zhao, Vikas Kumar, Sergey Levine, and Chelsea Finn.
\newblock Learning fine-grained bimanual manipulation with low-cost hardware.
\newblock In \emph{Robotics: Science and Systems}, 2023.
\newblock URL \url{https://arxiv.org/abs/2304.13705}.

\bibitem[Chi et~al.(2023)Chi, Xu, Feng, Cousineau, Du, Burchfiel, Tedrake, and Song]{chi2023diffusion}
Cheng Chi, Zhenjia Xu, Siyuan Feng, Eric Cousineau, Yilun Du, Benjamin Burchfiel, Russ Tedrake, and Shuran Song.
\newblock Diffusion policy: Visuomotor policy learning via action diffusion.
\newblock In \emph{Robotics: Science and Systems}, 2023.
\newblock URL \url{https://arxiv.org/abs/2303.04137}.

\bibitem[Yu et~al.(2025)Yu, Zhang, Zhu, Yuan, Zuo, Yue, Dai, Fan, Liu, Liu, et~al.]{yu2025dapo}
Qiying Yu, Zheng Zhang, Ruofei Zhu, Yufeng Yuan, Xiaochen Zuo, Yu~Yue, Weinan Dai, Tiantian Fan, Gaohong Liu, Lingjun Liu, et~al.
\newblock {DAPO}: An open-source {LLM} reinforcement learning system at scale.
\newblock arXiv:2503.14476, 2025.
\newblock URL \url{https://arxiv.org/abs/2503.14476}.

\bibitem[Liu et~al.(2023)Liu, Zhu, Gao, Feng, Liu, Zhu, and Stone]{liu2023libero}
Bo~Liu, Yifeng Zhu, Chongkai Gao, Yihao Feng, Qiang Liu, Yuke Zhu, and Peter Stone.
\newblock {LIBERO}: Benchmarking knowledge transfer for lifelong robot learning.
\newblock In \emph{Advances in Neural Information Processing Systems}, 2023.
\newblock URL \url{https://arxiv.org/abs/2306.03310}.

\bibitem[{Qwen Team}(2026)]{qwen2026model}
{Qwen Team}.
\newblock {Qwen3.8-27B} model card.
\newblock Hugging Face model card, 2026.
\newblock URL \url{https://huggingface.co/Qwen/Qwen3.8-27B}.

\bibitem[Zhou et~al.(2025)Zhou, Xu, Tie, Chen, Zhang, Chu, Zhou, and Sun]{zhou2025liberopro}
Xueyang Zhou, Yangming Xu, Guiyao Tie, Yongchao Chen, Guowen Zhang, Duanfeng Chu, Pan Zhou, and Lichao Sun.
\newblock {LIBERO-PRO}: Towards robust and fair evaluation of vision-language-action models beyond memorization.
\newblock arXiv:2510.03827, 2025.
\newblock URL \url{https://arxiv.org/abs/2510.03827}.

\bibitem[Bai et~al.(2025)Bai, Chen, Liu, Wang, Ge, Song, Dang, Wang, Wang, Tang, et~al.]{bai2025qwen25vl}
Shuai Bai, Keqin Chen, Xuejing Liu, Jialin Wang, Wenbin Ge, Sibo Song, Kai Dang, Peng Wang, Shijie Wang, Jun Tang, et~al.
\newblock {Qwen2.5-VL} technical report.
\newblock arXiv:2502.13923, 2025.
\newblock URL \url{https://arxiv.org/abs/2502.13923}.

\bibitem[Liu et~al.(2026)Liu, Fang, Zhang, Wang, Zhang, Wu, Xu, Gao, and Li]{liu2026criticjepa}
Xvyuan Liu, Jianjie Fang, Honglin Zhang, Zhaolu Wang, Xin Zhang, Wei Wu, Fengli Xu, Chen Gao, and Yong Li.
\newblock {CriticJEPA}: World models are better critics than optimizers.
\newblock arXiv:2611.32357, 2026.
\newblock URL \url{https://arxiv.org/abs/2611.32357}.

\bibitem[Su et~al.(2026)Su, Liu, Jin, Dou, Hu, Yue, Li, Liu, Xu, Fang, Zhang, Yang, Yang, Gao, Yan, Li, and Wu]{su2026worldscapepolicy}
Haisheng Su, Zongdai Liu, Xin Jin, Haoxuan Dou, Chengming Hu, Zhaokun Yue, Baorun Li, Zhanwang Liu, Ruiyan Xu, Jianjie Fang, Xin Zhang, Zhenjie Yang, Xue Yang, Chen Gao, Junchi Yan, Yong Li, and Wei Wu.
\newblock {WorldScape Policy 2.0}: Empowering steerable world action modeling with reasoning-augmented memory and in-context learning.
\newblock arXiv:2607.18840, version 4, 2026.
\newblock URL \url{https://arxiv.org/abs/2607.18840v4}.

\bibitem[Hafner et~al.(2023)Hafner, Pasukonis, Ba, and Lillicrap]{hafner2023dreamer}
Danijar Hafner, Jurgis Pasukonis, Jimmy Ba, and Timothy Lillicrap.
\newblock Mastering diverse domains through world models.
\newblock arXiv:2301.04104, 2023.
\newblock URL \url{https://arxiv.org/abs/2301.04104}.

\bibitem[Schulman et~al.(2017)Schulman, Wolski, Dhariwal, Radford, and Klimov]{schulman2017ppo}
John Schulman, Filip Wolski, Prafulla Dhariwal, Alec Radford, and Oleg Klimov.
\newblock Proximal policy optimization algorithms.
\newblock arXiv:1707.06347, 2017.
\newblock URL \url{https://arxiv.org/abs/1707.06347}.

\bibitem[Liu et~al.(2025)Liu, Chen, Li, Qi, Pang, Du, Lee, and Lin]{liu2025drgrpo}
Zichen Liu, Changyu Chen, Wenjun Li, Penghui Qi, Tianyu Pang, Chao Du, Wee~Sun Lee, and Min Lin.
\newblock Understanding {R1-Zero-Like} training: A critical perspective.
\newblock arXiv:2503.20783, 2025.
\newblock URL \url{https://arxiv.org/abs/2503.20783}.

\bibitem[Zhang et~al.(2026{\natexlab{b}})Zhang, Hao, Xu, and Li]{zhang2026rlcircuits}
Honglin Zhang, Qianyue Hao, Fengli Xu, and Yong Li.
\newblock Reinforcement learning fine-tuning enhances activation intensity and diversity in the internal circuitry of {LLMs}.
\newblock In \emph{International Conference on Learning Representations}, 2026{\natexlab{b}}.
\newblock URL \url{https://openreview.net/forum?id=tzS9roOTdj}.

\bibitem[Oh et~al.(2018)Oh, Guo, Singh, and Lee]{oh2018sil}
Junhyuk Oh, Yijie Guo, Satinder Singh, and Honglak Lee.
\newblock Self-imitation learning.
\newblock In \emph{International Conference on Machine Learning}, 2018.
\newblock URL \url{https://arxiv.org/abs/1806.05635}.

\bibitem[Schaul et~al.(2016)Schaul, Quan, Antonoglou, and Silver]{schaul2016per}
Tom Schaul, John Quan, Ioannis Antonoglou, and David Silver.
\newblock Prioritized experience replay.
\newblock In \emph{International Conference on Learning Representations}, 2016.
\newblock URL \url{https://arxiv.org/abs/1511.05952}.

\bibitem[Singh et~al.(2024)Singh, Co-Reyes, Agarwal, Anand, Patil, Garcia, Liu, Harrison, Lee, Xu, et~al.]{singh2024restem}
Avi Singh, John~D. Co-Reyes, Rishabh Agarwal, Ankesh Anand, Piyush Patil, Xavier Garcia, Peter~J. Liu, James Harrison, Jaehoon Lee, Kelvin Xu, et~al.
\newblock Beyond human data: Scaling self-training for problem-solving with language models.
\newblock \emph{Transactions on Machine Learning Research}, 2024.
\newblock URL \url{https://arxiv.org/abs/2312.06585}.

\bibitem[Yue et~al.(2024)Yue, Ni, Zhang, Zheng, Liu, Zhang, Stevens, Jiang, Ren, Sun, et~al.]{yue2024mmmu}
Xiang Yue, Yuansheng Ni, Kai Zhang, Tianyu Zheng, Ruoqi Liu, Ge~Zhang, Samuel Stevens, Dongfu Jiang, Weiming Ren, Yuxuan Sun, et~al.
\newblock {MMMU}: A massive multi-discipline multimodal understanding and reasoning benchmark for expert {AGI}.
\newblock In \emph{Proceedings of the IEEE/CVF Conference on Computer Vision and Pattern Recognition}, 2024.
\newblock URL \url{https://arxiv.org/abs/2311.16502}.

\bibitem[Yue et~al.(2025)Yue, Zheng, Ni, Wang, Zhang, Tong, Sun, Yu, Zhang, Sun, Su, Chen, and Neubig]{yue2025mmmupro}
Xiang Yue, Tianyu Zheng, Yuansheng Ni, Yubo Wang, Kai Zhang, Shengbang Tong, Yuxuan Sun, Botao Yu, Ge~Zhang, Huan Sun, Yu~Su, Wenhu Chen, and Graham Neubig.
\newblock {MMMU-Pro}: A more robust multi-discipline multimodal understanding benchmark.
\newblock In \emph{Annual Meeting of the Association for Computational Linguistics}, 2025.
\newblock URL \url{https://aclanthology.org/2025.acl-long.736/}.

\bibitem[Rein et~al.(2023)Rein, Hou, Stickland, Petty, Pang, Dirani, Michael, and Bowman]{rein2023gpqa}
David Rein, Betty~Li Hou, Asa~Cooper Stickland, Jackson Petty, Richard~Yuanzhe Pang, Julien Dirani, Julian Michael, and Samuel~R. Bowman.
\newblock {GPQA}: A graduate-level {Google-Proof} {Q\&A} benchmark.
\newblock arXiv:2311.12022, 2023.
\newblock URL \url{https://arxiv.org/abs/2311.12022}.

\bibitem[Jain et~al.(2024)Jain, Han, Gu, Li, Yan, Zhang, Wang, Solar-Lezama, Sen, and Stoica]{jain2024lcb}
Naman Jain, King Han, Alex Gu, Wen-Ding Li, Fanjia Yan, Tianjun Zhang, Sida Wang, Armando Solar-Lezama, Koushik Sen, and Ion Stoica.
\newblock {LiveCodeBench}: Holistic and contamination free evaluation of large language models for code.
\newblock arXiv:2403.07974, 2024.
\newblock URL \url{https://arxiv.org/abs/2403.07974}.

\end{thebibliography}
\endgroup

\clearpage
\appendix
\section[Asymptotic Scaling, General Intelligence Retention, and Cross-Embodiment Transfer]{Asymptotic Scaling, General Intelligence Retention, and\\Cross-Embodiment Transfer}
\label{app:warm_start}

\renewcommand{\thefigure}{A.\arabic{figure}}
\setcounter{figure}{0}
\renewcommand{\thetable}{A.\arabic{table}}
\setcounter{table}{0}

To evaluate Phycoder's asymptotic ceiling, general multimodal reasoning retention, and zero-shot cross-embodiment transfer in the high-success regime, we initialize from a warm-started Base manipulation checkpoint and apply continued online SPARK reinforcement learning across normalized online training progress from 0\% to 100\%.

\begin{figure}[ht!]
  \centering
  \includegraphics[width=0.90\textwidth]{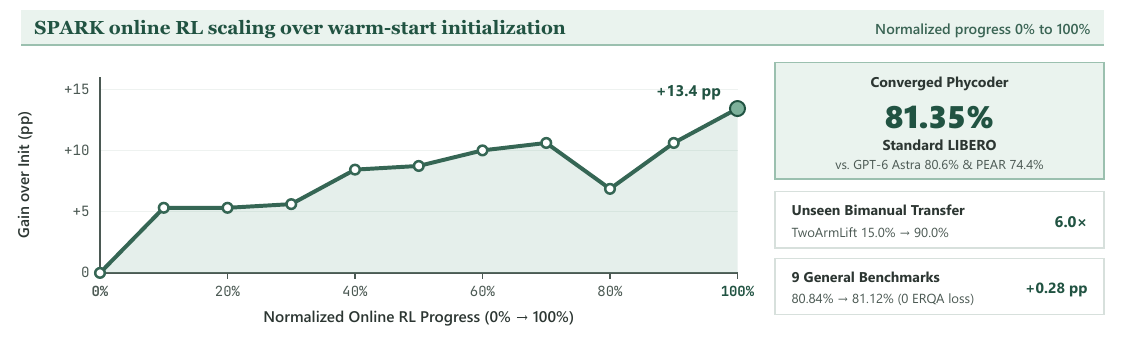}
  \vskip -0.06in
  \caption{\textbf{Relative online SPARK RL scaling gain on warm-started Phycoder.} Measuring net gain over warm-start initialization across normalized online RL progress from 0\% to 100\% reveals a steady \textbf{13.4-percentage-point} climb on the held-out monitor, converging to \textbf{\metric{WARM_STD2000}} on the Standard LIBERO benchmark and surpassing both PEAR at \metric{PEAR_LIBERO} and GPT-6 Astra at \metric{PEAR_AST_MAX}.}
  \label{fig:warm_scaling}
\end{figure}

\begin{figure}[ht!]
  \centering
  \includegraphics[width=0.90\textwidth]{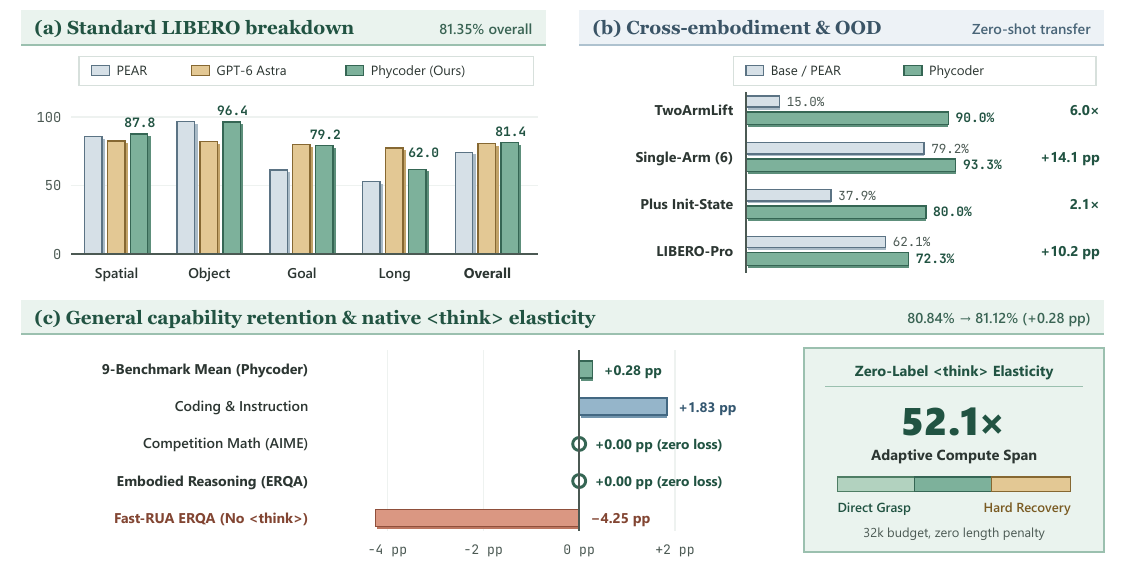}
  \vskip -0.06in
  \caption{\textbf{Asymptotic manipulation, cross-embodiment transfer, and general intelligence scorecard for warm-started Phycoder.} \emph{Panel a:} Standard LIBERO suite breakdown comparing converged Phycoder at \metric{WARM_STD2000} trained via SPARK against GPT-6 Astra at \metric{PEAR_AST_MAX} and PEAR at \metric{PEAR_LIBERO}. \emph{Panel b:} Zero-shot cross-embodiment and perturbation transfer across unseen bimanual TwoArmLift at \(6.0\times\), unseen single-arm tasks, LIBERO-Plus Initial-State shifts at \(2.1\times\), and LIBERO-Pro. \emph{Panel c:} Capability-domain general intelligence retention across nine benchmarks showing a \metric{WARM_TABLE6_GAIN} mean gain and exact zero loss on ERQA versus Fast-RUA's 4.25-percentage-point ERQA drop, paired with Phycoder's \metric{WARM_THINK_ELASTICITY} zero-label adaptive \texttt{<think>} span.}
  \label{fig:warm_scorecard}
\end{figure}

As shown in Figures~\ref{fig:warm_scaling} and~\ref{fig:warm_scorecard}, continued online SPARK delivers a \textbf{13.4-percentage-point} gain over initialization and brings Phycoder to \textbf{\metric{WARM_STD2000}} on the Standard LIBERO benchmark, achieving \metric{WARM_STD2000_SPATIAL} on Spatial, \metric{WARM_STD2000_OBJECT} on Object, \metric{WARM_STD2000_GOAL} on Goal, and \metric{WARM_STD2000_LONG} on Long, surpassing both PEAR at \metric{PEAR_LIBERO} and GPT-6 Astra at \metric{PEAR_AST_MAX}. Under out-of-distribution shifts and zero-shot cross-embodiment transfer, converged Phycoder reaches \metric{WARM_LIBERO_PRO} on LIBERO-Pro versus PEAR's \metric{PEAR_PRO}, achieves \metric{WARM_LIBERO_PLUS_INIT} on LIBERO-Plus initial-state shifts for a \(2.1\times\) improvement over PEAR's \metric{PEAR_PLUS_INITIAL_STATE}, lifts six unseen single-arm tasks from \metric{WARM_SINGLE_ARM_BASE} to \metric{WARM_SINGLE_ARM_FINAL}, and jumps \textbf{\(6.0\times\)} zero-shot on unseen bimanual TwoArmLift from \textbf{\metric{WARM_TWOARMLIFT_BASE} to \metric{WARM_TWOARMLIFT_FINAL}}. Across nine general reasoning benchmarks~\citep{yue2024mmmu,yue2025mmmupro,rein2023gpqa,jain2024lcb,gemini2025erqa}, Phycoder improves mean performance from \textbf{\metric{WARM_TABLE6_BASE} to \metric{WARM_TABLE6_FINAL}} for a net \textbf{\metric{WARM_TABLE6_GAIN}} gain, boosting coding and instruction following by 1.83 percentage points while preserving exact zero regression on competition math and embodied reasoning on ERQA, in sharp contrast to Fast-RUA's 4.25-percentage-point ERQA loss. Simultaneously, Phycoder exhibits a \textbf{\metric{WARM_THINK_ELASTICITY}} zero-label adaptive \texttt{<think>} span under a single 32k budget.

\end{document}